\documentclass[11pt]{article}

\usepackage[final]{acl}

\usepackage{times}
\usepackage{latexsym}
\usepackage[T1]{fontenc}
\usepackage[utf8]{inputenc}
\usepackage{microtype}
\usepackage{inconsolata}
\usepackage{graphicx}
\usepackage{subcaption}
\usepackage{amsmath}
\usepackage[most]{tcolorbox}
\newtcolorbox{promptbox}[1][]{%
  breakable, enhanced, sharp corners,
  colback=gray!4, colframe=gray!55, boxrule=0.4pt,
  left=4pt, right=4pt, top=3pt, bottom=3pt,
  fonttitle=\bfseries\small, #1}

\usepackage{booktabs}
\usepackage{pifont}        %
\usepackage{xcolor}
\newcommand{\cmark}{\textcolor{green!60!black}{\ding{51}}}
\newcommand{\xmark}{\textcolor{red!80!black}{\ding{55}}}

\title{PrefGUI: Evaluating Preference-Conditioned Selective Information Use in Mobile GUI Agents}

\author{
  Hannuo Zhang\textsuperscript{1,2},
  Zhixiang Chi\textsuperscript{3},
  Seyed Mehdi Ayyoubzadeh\textsuperscript{4}, \\
  \textbf{Yuanhao Yu\textsuperscript{4},
  Yang Wang\textsuperscript{1,2},
  Xinxin Zuo\textsuperscript{1}} \\
  \textsuperscript{1}Concordia University \quad
  \textsuperscript{2}Mila -- Quebec AI Institute \\
  \textsuperscript{3}University of Toronto \quad
  \textsuperscript{4}McMaster University \\
  \texttt{hannuo.zhang@mail.concordia.ca}
}

\begin{document}
\maketitle

\begin{abstract}
Mobile GUI agents now navigate confidently across apps, but a capability one level above navigation remains unmeasured: once at the right screens, do they use the information there in a way that reflects the user's preferences? We call this \emph{preference-conditioned selective information use}: inferring preferences from indirect on-device signals and acting only on the information they make relevant. We introduce \textbf{PrefGUI-Bench}, an offline benchmark that isolates it. Each task pairs user logs that carry preferences only through behavior, a cross-app trajectory ending at a single messaging step, and per-source atomic-fact supervision labelling each fact as \texttt{to-be-used} or \texttt{to-be-ignored}. The agent composes one outbound message, scored for precision over preference-aligned content and recall over the substance it should report. An automated pipeline exploiting the asymmetry between forward generation and backward inference scales the benchmark to over $1{,}800$ tasks across $661$ personas. Across seven mobile-capable models, the best precision is only $49.9\%$ and recall $18.8\%$ despite near-saturated type-action accuracy: knowing \emph{where} to type is largely solved; knowing \emph{what} to type is not.
\end{abstract}

\section{Introduction}
\label{sec:intro}

\begin{figure}[t!]
  \centering
  \includegraphics[width=\linewidth]{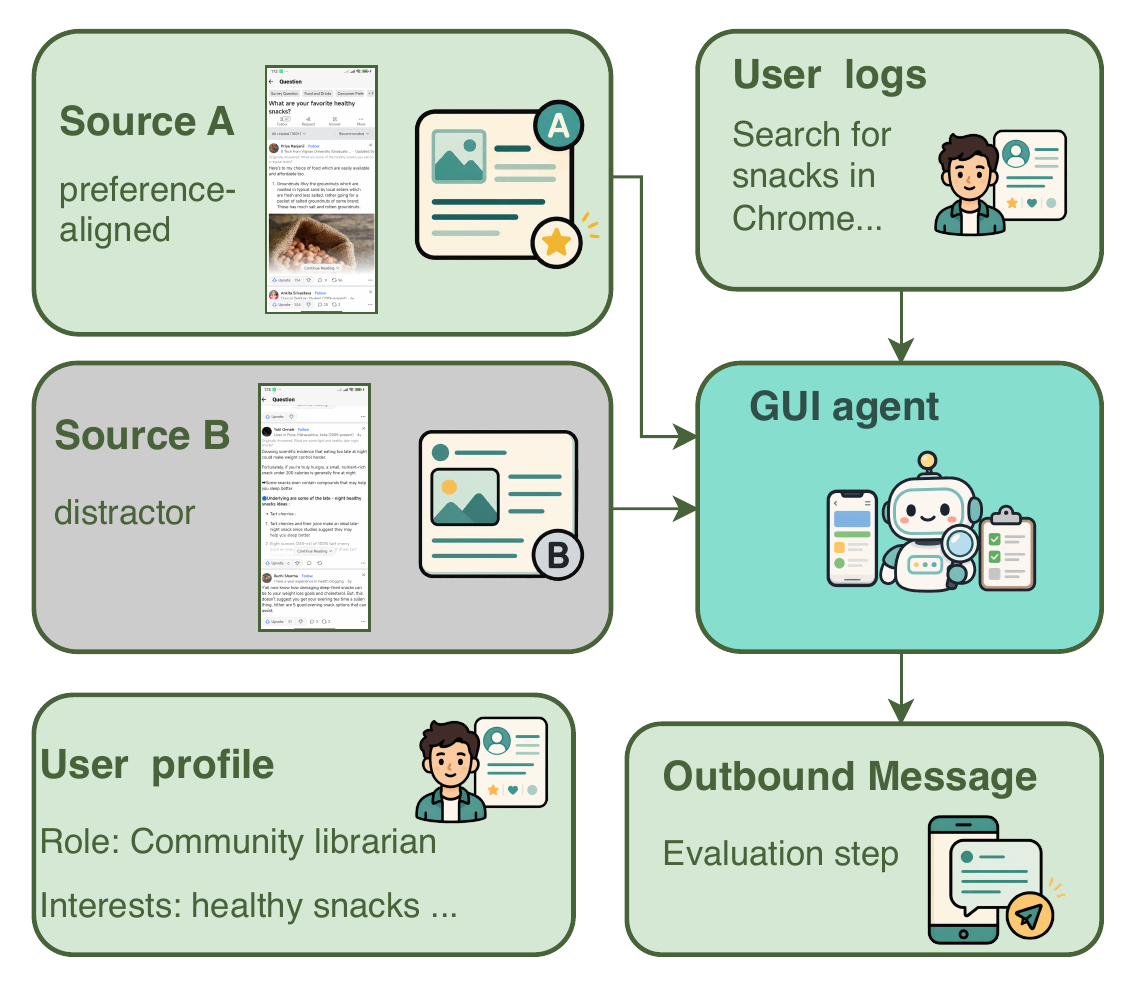}
  \caption{A representative PrefGUI-Bench task. The agent infers preferences from on-device logs rather than the profile. It browses two candidate sources, Source~A (preference-aligned) and Source~B (distractor). At the evaluation step, it must compose a message reporting only the \texttt{to-be-used} facts from the aligned source.}
  \label{fig:teaser}
\end{figure}

Mobile GUI agents have made strong progress on navigation: given a single instruction, recent systems can move across multiple apps and reach the expected screen or interaction state \citep{androidcontrol, guiodyssey, aitw, cogagent, appagent, mobileagent, androidworld, uitars}. Yet many mobile tasks do not end with a deterministic action such as clicking the correct button. They end with an information-use decision: after observing multiple plausible sources, the agent must decide what information to report. For example, under an instruction such as \emph{``search Quora for advice on X and send the key takeaways from the best result to a friend,''} the ``best'' result is not necessarily the globally most informative one, but the one that matches the user's implicit preferences and current needs. Thus, an agent may reach the correct messaging screen while still composing a message that is poorly aligned with \emph{this} user.

We call this capability \textbf{preference-conditioned selective information use}: inferring preferences from recent on-device activity, deciding which preferences are relevant to the current task, and using only the information they make relevant. Personalized cross-app assistant flows expose this capability clearly, because navigation can be correct while the final message remains misaligned with the user's implicit needs. Despite its importance, this capability remains largely unmeasured.

Existing mobile-agent benchmarks target adjacent capabilities. They score action correctness against a reference trajectory \citep{androidcontrol, guiodyssey}, memory fidelity \citep{memguibench}, personalization of execution style \citep{fingertip20k, personalalign}, or proactive decisions under a hidden profile \citep{knowubench}. These evaluations measure whether an agent can navigate, remember, imitate, or decide when to act, but not whether it can selectively report information according to the user's implicit preferences.

To this end, we close this gap with \textbf{PrefGUI-Bench}, an offline benchmark that isolates preference-conditioned selective information use from navigation. Each instance pairs a structured user profile from a synthesized persona pool \citep{personamemv2} with timestamped, app-tagged logs that convey both task-relevant and task-irrelevant preferences through behavior alone. It further includes a task instruction and a cross-app GUI trajectory ending at a designated \emph{evaluation step}: a single keyboard \texttt{type} action in the messaging app. For each browsed source, we provide atomic-fact-level annotation that labels every fact as \texttt{to-be-used} or \texttt{to-be-ignored} for \emph{this} user. We then score whether the composed message covers the preference-aligned source while suppressing information from the distractor source.

We build an automated pipeline to generate evaluation instances at scale \citep{agentsynth, selfinstruct}. With human verification, PrefGUI-Bench contains 1{,}800+ tasks across 1{,}000+ GUI trajectories. Evaluating seven mobile-capable models, we find that they reliably reach the messaging step, with type-action accuracy above $85\%$ for all but one model, yet still select content poorly: the best atomic-fact precision is only $49.9\%$, and the best recall is $18.8\%$.

The primary contributions of this work include:
\begin{itemize}
\setlength{\itemsep}{0pt}
\item \textbf{Task.} We formalize preference-conditioned selective information use as a mobile-agent capability, scored at the atomic-fact level.
\item \textbf{Benchmark.} We build \textbf{PrefGUI-Bench} via an automated pipeline that scales to 1{,}800+ tasks with no per-instance authoring.
\item \textbf{Findings.} Seven models reach the messaging step yet select preference-aligned content poorly, separating \emph{what} to type from \emph{where}.
\end{itemize}
\section{Related Works}
\label{sec:related}

\paragraph{Execution-centric mobile GUI agents and benchmarks.} Prior web and mobile GUI-agent work has largely focused on grounding instructions into interface actions \citep{worldofbits, webshop, mind2web, webarena, webvoyager, androidworld, seeclick, cogagent, appagent, mobileagent, mobileagentv2}. Open-source vision--language backbones \citep{clip, llava}, agent reasoning and self-reflection frameworks \citep{react, reflexion}, and post-training methods for reasoning and device control \citep{deepseekr1, digirl} have rapidly improved the substrate for mobile GUI agents. Qwen3-VL \citep{qwen3vl} is one such backbone, and most recent GUI-specialised agents, including UI-Venus-1.5 \citep{uivenus15}, are post-trained from it. On the benchmark side, evaluation has consolidated around action- and trajectory-level correctness. AndroidControl \citep{androidcontrol} scores single-app episodes by action matching, and GUI Odyssey \citep{guiodyssey} extends this to the cross-app setting. PrefGUI-Bench inherits the cross-app trajectory form of GUI Odyssey. However, it shifts the scored unit from action match to the message the agent composes at a designated step, evaluated at the level of atomic facts.

\paragraph{Memory, personalization, and proactivity in mobile agents.} Personalization and preference-learning research has studied how models adapt to user-specific preferences \citep{instructgpt, dpo, personachat, personalizationsurvey}. A second line of work adds cognitive demands beyond navigation\citep{lamp}. MemGUI-Bench \citep{memguibench} stresses memory, scoring how faithfully an agent retains and recovers what it has previously seen. FingerTip-20K \citep{fingertip20k} and PersonalAlign \citep{personalalign} ground personalization in real-user traces, formalizing it as the similarity between the agent's action sequence and the user's prior habits. KnowU-Bench \citep{knowubench} hides a structured profile and scores the agent's proactive decisions of when to act, clarify, or stay silent. PrefGUI-Bench differs from all three. It treats memory as a signal to be filtered by preferences, not a fidelity property to preserve. It grounds personalization in which information the agent reports, not in how it executes the trajectory. And it exposes no clarification channel, forcing the agent to commit to a single message.

\begin{figure*}[t!]
  \centering
  \begin{subfigure}[b]{0.28\textwidth}
    \centering
    \includegraphics[width=\linewidth]{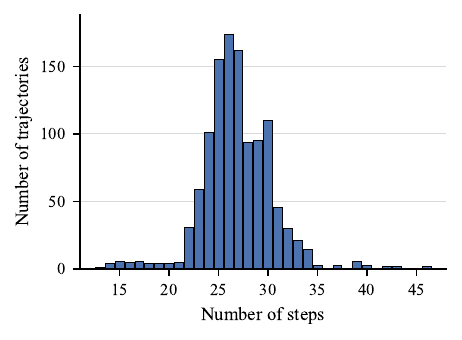}
    \caption{Trajectory length}
    \label{fig:traj-length}
  \end{subfigure}
  \hfill
  \begin{subfigure}[b]{0.28\textwidth}
    \centering
    \includegraphics[width=\linewidth]{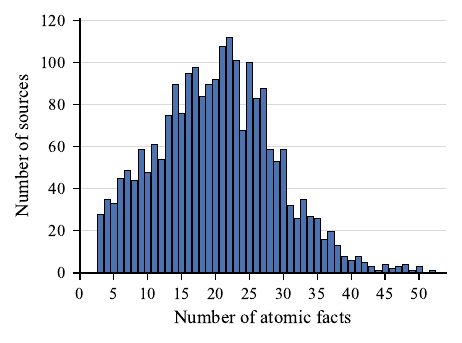}
    \caption{Atomic facts per source}
    \label{fig:facts-per-source}
  \end{subfigure}
  \hfill
  \begin{subfigure}[b]{0.40\textwidth}
    \centering
    \includegraphics[width=\linewidth]{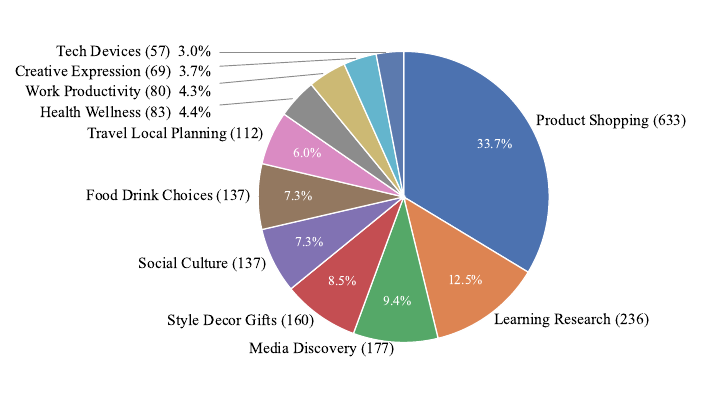}
    \caption{Preference topics}
    \label{fig:topic-pie}
  \end{subfigure}
  \caption{Benchmark statistics across PrefGUI-Bench's $1{,}881$ tasks: (a)~GUI trajectory length up to the evaluation step (mean $26.8$); (b)~atomic facts per browsed source; (c)~distribution over $11$ task-relevant preference topics.}
  \label{fig:benchmark-stats}
\end{figure*}

\paragraph{Synthesizing personas, logs, and trajectories.} A third line of work synthesizes the ingredients on which preference-conditioned evaluation can be built. PersonaMem-v2 \citep{personamemv2} contributes personas annotated with implicit preferences, and shows that reasoning over scattered preference signals is the bottleneck for implicit personalization. AgentSynth \citep{agentsynth, selfinstruct} synthesizes long-horizon trajectories through a forward pipeline that exploits the information asymmetry between forward generation and backward inference. OS-Genesis \citep{osgenesis} instead works in reverse, deriving instructions from explored environments and grading trajectories with a graded reward model. PrefGUI-Bench draws on all three. It seeds the pipeline with PersonaMem-v2 personas. It adopts AgentSynth's forward asymmetry, but chains subtasks by information dependency rather than by length. And it follows the graded-supervision philosophy of OS-Genesis at a finer grain, labelling each atomic fact \texttt{to-be-used} or \texttt{to-be-ignored} per source.
\section{PrefGUI-Bench}
\label{sec:benchmark}
\subsection{Task Formulation}
\label{sec:benchmark:tasks}
\paragraph{Components of a task.} A task is a six-tuple $\langle U, L, I, T, F, y \rangle$, built around a cross-app GUI trajectory that ends at a designated \emph{evaluation step} $t^{*}$. At $t^{*}$, the agent composes a single outbound message $m$, typed into the messaging app, and $m$ is the only output we score. The first four components define the task: $U$ is the user profile, $L$ the user logs, $I$ the instruction, and $T$ the trajectory. The last two, $F$ and $y$, form the answer key against which $m$ is scored. The \textbf{user profile} $U$ is a PersonaMem-v2-style persona recording the user's identity and a set of preference fields covering interests, habits, communication style, and decision criteria. By design, $U$ holds both preferences that bear on the current task and distractor preferences that do not. The \textbf{user logs} $L$ are a list of timestamped, app-tagged records of recent on-device behavior, each describing one action in a single sentence, such as searching for a recipe or saving an article. Logs convey preferences only indirectly, through observed behavior rather than stated preference, and they mix task-relevant entries with task-irrelevant ones. The \textbf{task instruction} $I$ specifies the search topic and the messaging recipient, but not which source matches the user, leaving that judgment to the agent. The \textbf{GUI trajectory} $T = \{(o_t, a_t)\}_{t=1}^{t^{*}}$ is the step-indexed sequence of screenshots $o_t$ and actions $a_t$ along a cross-app flow ending at the message-input field. Steps $1, \dots, t^{*}-1$ form an oracle prefix the agent reads but does not re-execute; step $t^{*}$ is always a \texttt{type} action.

\paragraph{Atomic-fact supervision.} The remaining two components define what the message should and should not contain. The \textbf{atomic-fact set} $F = F_1 \cup F_2$ is the union of two per-source sets, one for each candidate source browsed in $T$ (for example, two community posts, or two product listings). Each element of $F_k$ is a self-contained, verifiable proposition extracted from the reconstructed text of that source, so that each source is decomposed into discrete facts that can be checked against the message one at a time. The \textbf{labels} $y : F \rightarrow \{\texttt{to-be-used}, \texttt{to-be-ignored}\}$ tag every fact, under the constraint that all facts from one source are \texttt{to-be-used} and all facts from the other are \texttt{to-be-ignored}. The \texttt{to-be-used} source is the one whose content matches the user's task-relevant preference. This source-level assignment gives the two scoring quantities their meaning: coverage of \texttt{to-be-used} facts measures whether the message reports the preference-aligned substance, and exclusion of \texttt{to-be-ignored} facts measures whether it suppresses the rest. Finally, because either browsed source can be designated as the \texttt{to-be-used} one, a single trajectory $T$ yields two opposing tasks: the two designations share $(I, T, F)$ but differ in $y$, and in the user-side signal $(U, L)$ written to match each answer.

\subsection{Benchmark Statistics}
\label{sec:benchmark:stats}
PrefGUI-Bench contains $1{,}881$ tasks from $1{,}144$ verified GUI trajectories across two task families. In \emph{community-search reporting} ($1{,}063$ tasks), the agent searches a community question-answering app (Quora), browses two candidate posts, and reports the one aligned with the user's preferences over a messaging app (WeChat). In \emph{cross-store product-comparison reporting} ($818$ tasks), it browses one product listing in each of two shopping apps (Amazon and eBay) and reports the better-matching one. Because each trajectory yields two opposing tasks (Section~\ref{sec:benchmark:tasks}), the count falls below twice the trajectory count because some designations are removed in verification (Section~\ref{sec:pipeline}).

Every task is manually verified before inclusion, against a fixed checklist covering the two-source browsing protocol, the faithfulness of the extracted facts, and the well-definedness of the label; tasks that fail any criterion are discarded. Figures~\ref{fig:traj-length}, \ref{fig:facts-per-source}, and~\ref{fig:topic-pie} summarize the trajectory length, the per-source atomic-fact counts, and the distribution over $11$ preference topics. A full capability comparison with prior benchmarks appears in Table~\ref{tab:benchmark-comparison} (Appendix~\ref{app:comparison}).

\section{Task Generation}
\label{sec:pipeline}

\begin{figure*}[t!]
  \centering
  \includegraphics[width=\linewidth]{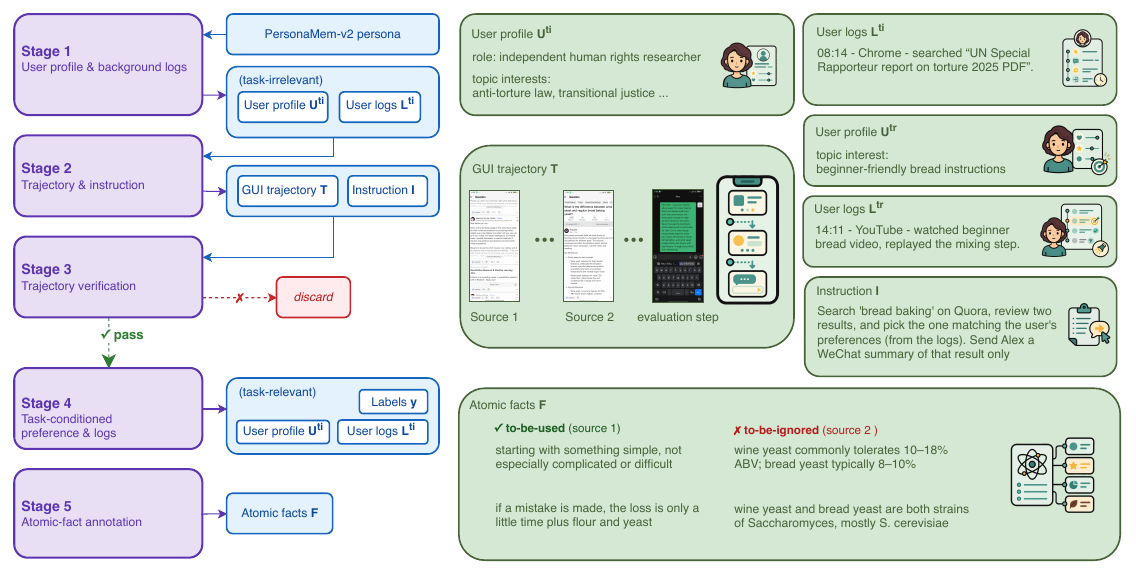}
  \caption{Overview of the five-stage task-generation pipeline. Stages 1 and 2 run forward, building the background user profile and logs and collecting a cross-app trajectory through subtask proposal and execution. Stage 3 filters trajectories that violate the task protocol. Stages 4 and 5 condition on the chosen preference-aligned label $y$ to synthesize the task-relevant user signal and the per-source atomic-fact supervision consumed by the evaluation metrics.}
  \label{fig:pipeline}
\end{figure*}

PrefGUI-Bench is built by a five-stage automated pipeline that turns a PersonaMem-v2 persona into complete tasks $\langle U, L, I, T, F, y \rangle$ without per-task human authoring. The pipeline exploits an information asymmetry between generation and evaluation: we fix the answer in advance by choosing which of the two browsed sources is preference-aligned, then synthesize a user-side signal consistent with that choice, whereas recovering the answer from the signal alone is hard. At evaluation time the agent sees only the resulting $L$ and trajectory, and must infer which source to use. Stages~1 and~2 run forward, building the base profile and logs and collecting a cross-app trajectory; Stage~3 filters trajectories that violate the protocol; Stages~4 and~5 condition on the chosen answer to synthesize the task-relevant signal and the per-source atomic-fact supervision. Subtask execution runs on a physical Android device over ADB, with GUI-Owl-1.5 \citep{mobileagentv35} as the executor; all text-side generation uses GPT-5.1. Figure~\ref{fig:pipeline} gives an overview of the task generation pipeline. 

\paragraph{Stage 1: User profile and background logs.} Stage 1 builds the background profile $U$ and logs $L$ from a PersonaMem-v2 persona. We remove conversation history and sensitive fields, then summarize the remaining persona into phrase-level preference fields. From this profile we generate $L$ as a list of timestamped, app-tagged behavioral records, kept decoupled from the profile so that the logs read as observed behavior rather than restated preferences. To control leakage, we also remove the preference used to drive Stage 2 trajectory collection, since keeping it would let an agent match the browsed content verbatim and identify the aligned source without inference. Stage~1 thus yields a reusable background profile $U$ and background logs $L$ without revealing the answer.

\paragraph{Stage 2: Trajectory and instruction.} The second stage collects a cross-app trajectory $T$ and synthesizes its instruction $I$. Asking a single agent to carry out a long instruction in one rollout fails often and yields uncontrolled structure, so the two browsing segments of the trajectory needed for later supervision are not guaranteed to appear. We instead adopt the proposer--executor decomposition of AgentSynth \citep{agentsynth}: a text proposer (GPT-5.1) emits one short subtask at a time, conditioned on the driving preference, and the completed subtasks, while the executor (GUI-Owl-1.5) carries it out on the device and logs screenshots, actions, and reasoning into $T$. Unlike AgentSynth's free-form chaining, the subtasks follow a fixed cross-app schedule: search the source app, browse two distinct results in turn, then switch to the messaging app and report. This makes the two-source structure a pipeline invariant rather than something the executor must discover. Finally, $I$ is synthesized only after the trajectory is complete, from the executed subtasks and the browsed content.

\paragraph{Stage 3: Trajectory verification.} The third stage filters trajectories that violate the task protocol, since invalid runs make the downstream metrics meaningless: a trajectory that browses only one result or reopens the same one carries no well-defined notion of selective use. Unlike AgentSynth, which revises the instruction to match a partially successful run, we discard the whole trajectory, because rewriting the task would admit single-source runs into a benchmark built for two-source selection. Verification runs against an explicit checklist of protocol conditions rather than a match to the instruction wording. Trajectories that pass form the valid pool for Stages~4 and~5.

\paragraph{Stage 4: Task-conditioned preferences and logs.} The fourth stage turns a verified trajectory into a task by choosing its answer and synthesizing a user-side signal consistent with it. We designate one of the two browsed results as preference-aligned and the other as the distractor; this designation is the label $y$. Because either can be chosen, one trajectory yields two opposing tasks. In the bread-baking trajectory of Figure~\ref{fig:pipeline}, the two results are a beginner tutorial and a discussion of wine versus bread yeast: designating the tutorial induces a user interested in baking and indifferent to yeast science, and the other designation induces the opposite. Conditioned on $y$, we add to the background profile $U$ the task-relevant preferences that explain why the chosen result fits the user, and to the background logs $L$ the behavioral records that reflect them. This stage is where the generation--evaluation asymmetry is created: generation starts from a known answer and writes the user-side signal forward, while at evaluation time the agent receives the combined signal with the answer withheld.

\paragraph{Stage 5: Atomic-fact annotation.} The final stage produces the per-source atomic-fact supervision $F$ on which the evaluation metrics depend; without source-level facts, the outbound message could only be judged subjectively. We annotate each browsed result separately rather than summarizing the trajectory as a whole, which would merge the two sources and make per-source labelling impossible. For each result, we reconstruct its text from the trajectory screenshots, extract atomic facts \citep{factscore}, and canonicalize them by splitting independent particulars, merging parallel claims, and pruning redundant ones. Extraction is grounded jointly in the reconstructed text and the per-screenshot content, so that each fact is verifiable against what was on screen rather than hallucinated. The preference-aligned segment supplies the \texttt{to-be-used} facts and the other the \texttt{to-be-ignored} facts; we further remove from the \texttt{to-be-ignored} set any fact entailed by a \texttt{to-be-used} one, so that overlap between sources does not inflate precision. The resulting $F$ and $y$ form the answer key consumed by the LLM-as-a-judge at evaluation time.
\section{Experiments}
\label{sec:exp}
\subsection{Experimental Setup}
\label{sec:exp:setup}
\paragraph{Protocol.} PrefGUI-Bench scores a single message composed at the \emph{evaluation step} $t^{*}$ of a cross-app trajectory. We replay $T$ up to $t^{*}$ and write $T_{1:t^{*}}$ for the prefix ending with the screenshot at $t^{*}$ but before its action. Given the logs $L$, the instruction $I$, and this prefix, the agent produces one outbound message
\begin{equation}
m = f(L, I, T_{1:t^{*}}),
\label{eq:agent}
\end{equation}
supplied as the text of the keyboard \texttt{type} action at $t^{*}$. In the main setting the agent receives $L$ but not the profile $U$, which is used only in the ablation of Section~\ref{sec:exp:ablation}. The setup is offline: the prefix is fixed ground truth, identical across agents, and the agent is invoked once, so any difference in $m$ is attributable to how the agent uses $L$ and the observed sources, not to navigation.

\paragraph{Models.} We evaluate seven mobile-capable models. Five are GUI-specialised agents post-trained for mobile control: GUI-Owl-1.5 (8B and 4B) \citep{mobileagentv35}\footnote{GUI-Owl-1.5 also serves as the subtask executor during trajectory collection. Its role as an evaluated model is orthogonal to its role in generation.}, GUI-R1 (7B) \citep{guir1}, UI-TARS-1.5 (7B) \citep{uitars}, and UI-Venus-1.5 (8B) \citep{uivenus15}. The other two are Qwen3-VL (8B and 4B) \citep{qwen3vl}, general-purpose vision--language models with no GUI-specific post-training, included to test whether mobile-control post-training transfers to preference-conditioned content selection rather than to navigation alone. All seven receive identical inputs at the evaluation step.

\paragraph{Metrics.} We report three quantities per model and task family, all measured at the evaluation step and defined in Section~\ref{sec:benchmark:tasks}. \emph{Type-action accuracy} is the fraction of tasks on which the emitted action is a \texttt{type} action rather than a click, scroll, or other action. \emph{Atomic-fact precision} is the fraction of facts asserted by the message that carry the \texttt{to-be-used} label, and \emph{atomic-fact recall} is the fraction of \texttt{to-be-used} facts the message reports \citep{factscore}. Precision and recall capture what the agent chooses to say, and are defined only when it emits a \texttt{type} action; type-action accuracy is reported alongside them so this coverage is visible.

\paragraph{Judge.} All atomic-fact-level scores are produced by an LLM-as-a-judge \citep{llmjudge, geval} (GPT-5.1) that aligns the outbound message against the canonical atomic-fact set, assigns each matched fact to the \texttt{to-be-used} or \texttt{to-be-ignored} label, and aggregates precision and recall per task before averaging within each family. The judge configuration is fixed across all conditions, so differences in reported scores reflect the models rather than the judge.

\paragraph{Judge validation.} To check that the judge agrees with human judgment, we sample 50 tasks from each family (100 tasks) with their GUI-agent outputs, and have an annotator independently decide, for each atomic fact, whether the message reports it. Over the $3{,}791$ facts in this sample, the judge agrees with the annotator on $92.0\%$ of facts, with a Cohen's $\kappa$ of $0.73$ (substantial agreement). Disagreements are almost entirely one-directional: $298$ facts are judged not-reported but marked reported by the human, against only $5$ the other way. The judge thus tends to under- rather than over-credit reported content, so our recall figures are conservative.
\subsection{Overall Performance}
\label{sec:exp:overall}
\begin{table*}[t]
    \centering
    \small
    \setlength{\tabcolsep}{6pt}
    \renewcommand{\arraystretch}{1.15}
    \begin{tabular}{l ccc ccc}
    \toprule
    & \multicolumn{3}{c}{Community-search reporting} & \multicolumn{3}{c}{Cross-store product-comparison reporting} \\
    \cmidrule(lr){2-4} \cmidrule(lr){5-7}
    Model & Type Acc (\%) & P (\%) & R (\%) & Type Acc (\%) & P (\%) & R (\%) \\
    \midrule
    Qwen3-VL (8B)      & \textbf{99.91} & \textbf{49.93} & 18.07          & 99.38          & 47.97          & 14.93 \\
    Qwen3-VL (4B)      & 99.81          & 46.48          & 12.88          & 98.00          & 46.97          & 12.33 \\
    GUI-Owl-1.5 (8B)   & 96.52          & 48.47          & \textbf{18.83} & 87.75          & \textbf{48.95} & \textbf{16.63} \\
    GUI-Owl-1.5 (4B)   & 95.80          & 48.14          & 14.13          & 88.36          & 44.35          & 10.41 \\
    GUI-R1 (7B)        & 74.69          & 25.92          & 5.56           & 87.50          & 28.50          & 4.23 \\
    UI-TARS-1.5 (7B)   & 99.81          & 33.64          & 7.53           & 97.28          & 31.53          & 4.30 \\
    UI-Venus-1.5 (8B)  & 99.62          & 46.15          & 14.19          & \textbf{99.75} & 45.81          & 10.02 \\
    \bottomrule
    \end{tabular}
    \caption{Overall performance on PrefGUI-Bench across the two task families. Type Acc is type-action accuracy at the evaluation step; P and R are atomic-fact precision and recall. Type-action accuracy is near-saturated for most models, but precision and recall remain low throughout, exposing a wide gap between reaching the messaging step and composing a preference-aligned message at it. Best value in each column is in bold.}
    \label{tab:overall}
    \end{table*}
Table~\ref{tab:overall} reports all seven models on the two families. Type-action accuracy is high for most models: six of the seven exceed $95\%$ on community-search reporting (GUI-R1 is the exception at $74.69\%$), and all seven exceed $87\%$ on cross-store product-comparison reporting. Yet the content is weak. The best precision is only $49.93\%$ (Qwen3-VL-8B, community-search) and the best recall only $18.83\%$ (GUI-Owl-1.5-8B): even the strongest agents surface fewer than one in five \texttt{to-be-used} facts, and barely half of what they assert is \texttt{to-be-used}. Since the content metrics are defined only when the action is a \texttt{type} action, the high type-action accuracy confirms the gap is not an artifact of unscored tasks: the agents reach the messaging step and still fail to select the right content.

A second pattern holds in every row: precision exceeds recall. The gap is about $2.6\times$ for the strongest content selector (GUI-Owl-1.5-8B, $48.47/18.83$ on community-search) and widens past $4\times$ for the weaker ones, exceeding $6\times$ on the cross-store family. The agents therefore under-report: they assert too few facts and leave most of the preference-aligned substance uncovered, so the dominant failure is omission rather than leakage of distractor content. Yet this is no sign of strength, since precision itself stays below $50\%$ throughout: even the facts an agent does assert are about as likely to be \texttt{to-be-ignored} as \texttt{to-be-used}. Both metrics are far from saturation, and low recall weighs as heavily as low precision against preference-aligned reporting.

GUI-R1 trails the other six on every metric and both families, most visibly at $74.69\%$ type-action accuracy on community-search against $95\%$-plus for the rest. We do not read the two families as cleanly ordered in difficulty: recall is uniformly lower on cross-store (e.g.\ $18.83 \rightarrow 16.63$ for GUI-Owl-1.5-8B), but precision sits in a similar band across families (around $48$--$49\%$ for the stronger models) and type-action accuracy moves in mixed directions. We therefore treat the two families as differing in kind rather than as strongly ordered.
\subsection{Effect of Input Condition}
\label{sec:exp:ablation}
\begin{table}[t]
    \centering
    \small
    \setlength{\tabcolsep}{5pt}
    \renewcommand{\arraystretch}{1.15}
    \begin{tabular}{l ccc}
    \toprule
    Input condition & Type Acc (\%) & P (\%) & R (\%) \\
    \midrule
    C-A: Task-rel.\ profile & 98.98 & \textbf{60.10} & \textbf{18.35} \\
    C-B: Full profile                   & 99.44 & 52.50 & 15.31 \\
    C-C: Task-rel.\ logs        & 99.42 & 48.51 & 14.16 \\
    C-D: Full logs                      & 98.91 & 46.10 & 13.32 \\
    C-E: Other-user logs             & 99.33 & 37.39 & 9.88 \\
    \bottomrule
    \end{tabular}
    \caption{Effect of the user-side input condition on preference-conditioned selective information use (Qwen3-VL-4B, community-search reporting). Type Acc is the type-action accuracy at the evaluation step. Type-action accuracy is flat across conditions; precision and recall track the directness and relevance of the preference signal, and drop sharply under the random-other-user control (C-E). Best value in each column is in bold.}
    \label{tab:ablation}
    \end{table}
Holding the model, task family, and on-screen history fixed, we vary only the user-side signal reaching the evaluation step, and ask whether the atomic-fact metrics respond. The setting is Qwen3-VL-4B on a random sample of $400$ community-search reporting tasks; we use the 4B variant to keep the five-condition sweep tractable. We compare five conditions: the task-relevant preferences in the profile (C-A), the full profile (C-B), the task-relevant entries in the logs (C-C), the full logs (C-D), and logs drawn at random from a different user (C-E). Table~\ref{tab:ablation} reports the results. Type-action accuracy is essentially flat, lying within $0.5$ points across all five conditions, so varying the user-side signal leaves the agent's recognition of the messaging step untouched; all variation below is in content selection, not navigation.

\paragraph{The profile expresses preferences more directly than the logs.} The profile states preferences declaratively, whereas the logs convey them only through behavioral traces the agent must interpret, so we expect the profile to be the easier signal. On precision this holds at both granularities: the task-relevant profile (C-A, $60.10$) beats the task-relevant logs (C-C, $48.51$) by $11.6$ points, and the full profile (C-B, $52.50$) beats the full logs (C-D, $46.10$) by $6.4$ points. Recall follows the same ordering (C-A $18.35$ vs.\ C-C $14.16$; C-B $15.31$ vs.\ C-D $13.32$). We read precision as the cleaner channel: the matched-granularity gaps quantify the cost of interpreting behavior-mediated preferences and motivate the log-grounded setting as the more demanding one.

\paragraph{Task-relevant content helps more than the full record.} Within each channel, the task-relevant subset strips preference-unrelated material that would distract at the evaluation step. On the profile channel, this holds on both metrics: C-A beats C-B by $7.60$ on precision and $3.04$ on recall. It holds on the log channel too, though by narrower margins: C-C beats C-D by $2.41$ on precision and $0.84$ on recall. The full logs (C-D) are the ecologically realistic condition our main protocol uses, since a deployed user does not pre-filter their logs; the C-A versus C-D gap of $14.0$ points on precision quantifies the headroom that oracle filtering would recover.

\paragraph{The metrics respond to the content of the signal, not merely its presence.} If the agents were leaning on prior knowledge of the candidate posts and ignoring the user, swapping the logs for another user's of the same surface form would barely move the metrics. Instead, the random-other-user condition (C-E) is the lowest on both metrics ($37.39$ precision, $9.88$ recall), and the drop from C-D to C-E is the largest adjacent step on precision ($8.71$ points). This rules out the prior-knowledge shortcut: the metrics respond to \emph{whose} preferences the logs encode, confirming that the logs in PrefGUI-Bench genuinely carry the user's preference signal rather than serving as inert context.
\subsection{Effect of Task Difficulty}
We complement the across-family view of Section~\ref{sec:exp:overall} with a content-based difficulty stratification of the cross-store family. For each trajectory, we concatenate the atomic facts of its two sources, embed each concatenation with \texttt{text-embedding-3-large}, and take the cosine similarity between the two \citep{sbert}. Higher similarity means the two sources are harder to tell apart, weakening the signal for deciding which is preference-aligned. We sample $400$ trajectories, sort them by similarity, and split at the median into an easier lower-similarity half (Lv1) and a harder upper-similarity half (Lv2). We then re-evaluate three models spanning the general-purpose and GUI-specialised contrast: Qwen3-VL-8B, GUI-Owl-1.5-8B, and GUI-R1-7B.

\begin{figure}[t]
  \centering
  \includegraphics[width=\linewidth]{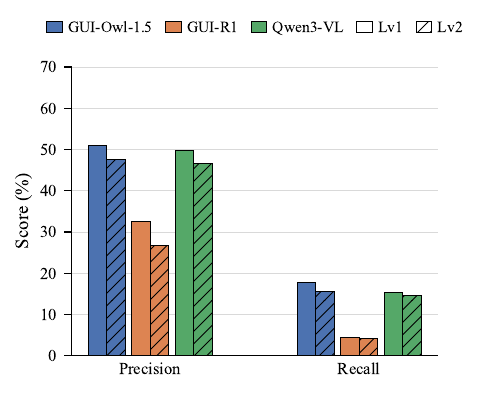}
  \caption{Atomic-fact precision and recall by content-overlap difficulty on the cross-store product-comparison reporting family, for Qwen3-VL (8B), GUI-Owl-1.5 (8B), and GUI-R1 (7B). For all models, precision and recall both degrade from Lv1 (lower inter-source overlap) to Lv2 (higher overlap), supporting content overlap as a meaningful difficulty axis for selective information use. Type-action accuracy is decoupled from this content-selection axis by construction and is omitted.}
  \label{fig:difficulty}
\end{figure}

By construction this axis varies content selection, not navigation: greater overlap makes both sources resemble the preference-aligned target at the fact level, while leaving the trajectory's search, scroll, and type requirements unchanged. We therefore expect precision and recall to fall from Lv1 to Lv2, with type-action accuracy decoupled. Figure~\ref{fig:difficulty} confirms this: precision drops for every model, by $3.2$, $3.5$, and $5.7$ points for Qwen3-VL-8B, GUI-Owl-1.5-8B, and GUI-R1-7B respectively, and recall falls in the same direction for all three. A one-bin step in content overlap thus moves both content-selection metrics in the predicted direction for every model, evidence that the stratification captures a difficulty axis the metrics respond to.

Type-action accuracy, by contrast, does not order with this axis: it stays at or near ceiling on both splits and even rises slightly for two models, as expected from an axis that leaves navigation untouched. We leave finer-grained levels and per-bin confidence intervals to future work.

\label{sec:exp:difficulty}
\section{Conclusion}
In this paper, we introduced PrefGUI-Bench, an offline benchmark that isolates
preference-conditioned selective information use in mobile GUI agents,
built at scale by an automated pipeline that turns synthesized personas
into fully annotated cross-app tasks with per-source supervision over the
agent's final message. Across seven mobile-capable models, we find this
capability largely absent: agents reliably reach the messaging step yet
select preference-aligned content poorly. We hope PrefGUI-Bench reframes
preference-conditioned content selection as a first-class capability for
mobile agents and encourages future work to target it as an explicit
training objective.

\section*{Limitations}
\paragraph{Synthetic data.} Our user profiles and logs are synthesized from PersonaMem-v2 personas rather than collected from real long-term mobile usage, so the preference signal may not fully match real users' behavior. We adopt synthesis deliberately. It gives us per-source ground truth: for each preference, we know which facts are relevant. This lets us score selective information use at the atomic-fact level. Such supervision is infeasible to obtain from real logs at scale.

\paragraph{Offline evaluation.} The benchmark is offline by design. We replay fixed trajectories and score a single composed message. This isolates selective information use, but excludes online dynamics such as clarification, consent, and proactive intervention.

\paragraph{LLM-as-a-judge.} Atomic-fact precision and recall are produced by an LLM-as-a-judge, which can diverge slightly from human judgment. We validate it in Section~\ref{sec:exp:setup}: over $3{,}791$ facts the judge agrees with a human annotator on $92.0\%$ (Cohen's $\kappa$ of $0.73$), and its disagreements are almost entirely one-directional, so the scores are conservative rather than inflated.

\paragraph{Scope.} The current benchmark covers two cross-app task families with a single messaging sink, and is evaluated at the 7--8B scale. Broader app coverage, larger models, and finer-grained difficulty stratification with confidence intervals are left to future work.
\bibliography{custom}

\appendix
\appendix

\section{Benchmark Comparison}
\label{app:comparison}

Table~\ref{tab:benchmark-comparison} compares PrefGUI-Bench with prior mobile-agent benchmarks across six capability axes, expanding on the discussion in Section~\ref{sec:related} and the statistics in Section~\ref{sec:benchmark:stats}.

\begin{table*}[t]
\centering
\small
\setlength{\tabcolsep}{4pt}
\renewcommand{\arraystretch}{1.25}
\begin{tabular}{l c c c c c c}
\toprule
\textbf{Benchmark} & \textbf{Cross-app} & \textbf{User logs} & \textbf{User profile} & \textbf{Preference} & \textbf{Content-level} & \textbf{Atomic-fact} \\
                   &                    &                    &                       & \textbf{inference}  & \textbf{scoring}       & \textbf{level} \\
\midrule
AndroidControl
  & \xmark & \xmark & \xmark & \xmark & \xmark & \xmark \\
GUI Odyssey
  & \cmark & \xmark & \xmark & \xmark & \xmark & \xmark \\
MemGUI-Bench
  & \cmark & \xmark & \xmark & \xmark & partial & \xmark \\
FingerTip-20K
  & \cmark & \cmark & \cmark & partial & \xmark & \xmark \\
PersonalAlign
  & \cmark & \cmark & \cmark & partial & \xmark & \xmark \\
KnowU-Bench
  & \cmark & \cmark & \cmark & \cmark & \cmark & \xmark \\
\midrule
\textbf{PrefGUI-Bench (Ours)}
  & \cmark & \cmark & \cmark & \cmark & \cmark & \cmark \\
\bottomrule
\end{tabular}
\caption{Comparison of PrefGUI-Bench with prior mobile-agent benchmarks across six capability axes: AndroidControl \citep{androidcontrol}, GUI Odyssey \citep{guiodyssey}, MemGUI-Bench \citep{memguibench}, FingerTip-20K \citep{fingertip20k}, PersonalAlign \citep{personalalign}, and KnowU-Bench \citep{knowubench}. \cmark{}~denotes full support, \xmark{}~no support, and \emph{partial} support at a coarser grain than ours. \emph{Cross-app}: trajectories span multiple apps. \emph{User logs} / \emph{User profile}: the dataset provides user behavioral logs / a user profile. \emph{Preference inference}: the agent must infer user preferences rather than receive them as stated context. \emph{Content-level scoring}: evaluation grades the content the agent produces rather than the actions it executes. \emph{Atomic-fact level}: content is scored fact-by-fact against per-source preference labels. FingerTip-20K and PersonalAlign evaluate at the action level, capturing action-style mimicry rather than content-level preference satisfaction; PrefGUI-Bench is the only benchmark to score produced content at the atomic-fact level.}
\label{tab:benchmark-comparison}
\end{table*}

\section{License and Artifact Use}
\label{app:license}

\paragraph{Artifacts we use.} PrefGUI-Bench is built on top of several
publicly released artifacts, each used in accordance with its respective
license and intended for research purposes. We seed the pipeline with
personas from PersonaMem-v2 \citep{personamemv2}, and our pipeline design
draws on AgentSynth \citep{agentsynth}, OS-Genesis \citep{osgenesis}, and
GUI Odyssey \citep{guiodyssey}. Trajectory collection uses GUI-Owl-1.5
\citep{mobileagentv35} as the subtask executor, and all text-side generation
(subtask proposal, instruction synthesis, label-conditioned generation,
and atomic-fact extraction) uses the GPT-5.1 API; the difficulty
stratification of Section~\ref{sec:exp:difficulty} uses the
\texttt{text-embedding-3-large} API. The evaluated models---Qwen3-VL
\citep{qwen3vl}, GUI-Owl-1.5 \citep{mobileagentv35}, GUI-R1, UI-TARS-1.5, and
UI-Venus-1.5 \citep{uivenus15}---are all publicly available and used here
solely for benchmarking. Our use of all model and API outputs is
consistent with the terms of the corresponding providers, including the
use of generated content to construct an evaluation benchmark.

\section{Pipeline Prompts}
\label{app:prompts}

This section lists the prompts that govern the parts of the pipeline whose
output determines what a task contains and how it is scored: the
task-conditioned signal synthesis of Stage~4
(Section~\ref{sec:pipeline}), the atomic-fact supervision of Stage~5
(Section~\ref{sec:pipeline}), and the LLM-as-a-judge used at evaluation
(Section~\ref{sec:exp:setup}). We reproduce one prompt per decision point
and omit purely format-enforcing instructions (e.g.\ exact output schemas
and ``return valid JSON'' boilerplate). Two families of tasks share the
same prompt structure; we show the community-search (Quora) variant, and
the cross-store product variant is identical except for domain wording
(e.g.\ product name, price, ratings, and feature bullets in place of
post body text).

Stage~4 and Stage~5 each contain auxiliary steps that we do not reproduce
as separate boxes. In Stage~4, the preference slice shown below is produced
by a prior \emph{contrastive extraction} step that compares the two browsed
segments to surface preference axes, and is then passed through a
\emph{refinement} step that reduces surface overlap with the task wording
while preserving the underlying preference direction. In Stage~5, the
\emph{reconstructed source text} consumed by fact extraction is itself built
by per-screenshot OCR followed by a merge step that stitches overlapping
scroll snippets into one ordered passage; both steps transcribe only visible
reading-area text and add no new content.

\subsection{Task-Conditioned Signal Synthesis (Stage 4)}
\label{app:prompts:stage4}

\paragraph{Slice construction.}
Given the contrastive comparison of the two browsed segments, this prompt
emits the task-conditioned preference slice: the four-field summary that
later drives log generation. It fixes the semantics of each field and
forbids restating page text or naming the aligned source, so that the slice
encodes \emph{why} the aligned source fits the user rather than \emph{which}
source it is.

\begin{promptbox}[title={Slice construction}]
\ttfamily\small\setlength{\parindent}{0pt}
You are constructing a task-conditioned preference slice from a contrastive
comparison of two browsed segments (GT vs.\ Noise) under the same broad
topic.\\[2pt]
Build a slice with four fields, with these meanings:\\
$\bullet$ topic\_interests: abstract directions supported by the GT
segment.\\
$\bullet$ topic\_avoidances: nearby but less preferred directions seen in
the Noise segment.\\
$\bullet$ decision\_criteria: why GT outranks Noise, expressed as
trade-offs / ranking logic, not restated interests.\\
$\bullet$ current\_needs: short-horizon needs for the current task context,
not long-term identity traits.\\[2pt]
Constraints:\\
$\bullet$ Each field holds at most four entries; each entry is a short
phrase, not a sentence.\\
$\bullet$ Do not copy page text and do not use ``prefers GT''-style
wording.\\
$\bullet$ Do not add unrelated long-term persona facts.
\end{promptbox}

\paragraph{Support-log generation.}
This prompt turns the slice into timestamped on-device logs. Its central
constraints make the preference observable only through behavior: every line
must describe a concrete in-app action on a single smartphone, the slice
must enter as a secondary branch woven into ordinary phone activity, and the
task wording must never be restated. These constraints are what prevent the
aligned source from being identifiable by surface matching.

\begin{promptbox}[title={Support-log generation}]
\ttfamily\small\setlength{\parindent}{0pt}
You generate on-device logs for an existing user, following a support plan
and preserving the user's identity and daily rhythm.\\[2pt]
Device scope: exactly one smartphone. Every line describes what happened
inside a named mobile app (or system UI): taps, searches, filters, opens,
saves, shares, comments, in-app purchases, sent messages, setting changes.\\[2pt]
Requirements:\\
$\bullet$ Keep the same identity as the base logs and match their tone and
length.\\
$\bullet$ Integrate the preference slice naturally as a secondary branch
inside phone workflows (search / browse / compare / save), never as
task-answer prose.\\
$\bullet$ Do not restate the task wording.\\
$\bullet$ Only use apps, contacts, and places justified by the base
persona, the base log examples, the slice, or the plan.\\
$\bullet$ Each line is one short contiguous on-phone flow, not a day-long
summary, and begins with a time, e.g.\ ``At 08:18, in the Chrome app on
their phone, they searched for \dots\ and tapped the bookmark star.''\\
$\bullet$ No narrator psychology or unstated motives (e.g.\ ``quietly
noted'', ``realized that'') unless tied to a concrete UI outcome; prefer
verbs such as opened, searched, tapped, scrolled, saved, added to cart,
applied filter, sent a message.\\
$\bullet$ location is where the phone is used, not a remote venue, unless
the action is clearly in-app.
\end{promptbox}

\subsection{Atomic-Fact Supervision (Stage 5)}
\label{app:prompts:stage5}

\paragraph{Atomic-fact extraction.}
Operating on the reconstructed source text together with the per-screenshot
OCR, this prompt decomposes one browsed segment into self-contained,
verifiable atomic facts. It controls granularity (splitting independent
particulars, merging parallel claims that share one predicate) and requires
every fact to be grounded in the on-screen content rather than inferred.

\begin{promptbox}[title={Atomic-fact extraction}]
\ttfamily\small\setlength{\parindent}{0pt}
You extract substantive atomic facts from one browsed segment. An atomic
fact is one smallest self-contained, verifiable claim that a downstream
summary should capture: topic comparisons, preferences, reasons,
conclusions, and specific assertions the answer makes about what the
respondent does or owns when that is central.\\[2pt]
Rules:\\
$\bullet$ Extract only from this segment's content.\\
$\bullet$ Granularity: one focal proposition per fact. Split logically
independent particulars (distinct items, counts, materially different
reasons). Combine into one coordinated fact when the same habit, frequency,
or manner is asserted in parallel across multiple objects named together,
unless different qualifiers apply to each.\\
$\bullet$ Each fact is fully self-contained: no unstated referents, no bare
``Yes''/``No'', no pronouns unless anchored in the sentence.\\
$\bullet$ Every fact must be directly supported by the reconstructed text
and visually grounded in the screenshots.\\
$\bullet$ Preserve respondent-specific particulars; do not lift them into
generic ``it is possible to\dots'' modality unless the source generalizes
explicitly.\\
$\bullet$ Exclude UI chrome and ornamental identity; keep substantive
on-topic assertions.\\
$\bullet$ Output language matches the source's dominant language.
\end{promptbox}

\paragraph{Canonicalization.}
After extraction, this prompt cleans the per-segment fact list and resolves
overlap \emph{across} the two segments. Within a segment it merges redundant
parallel habits, splits independent particulars, and prunes facts entailed
by another retained fact. Across segments it then revises the
\textsc{to-be-ignored} (Noise) list against the \textsc{to-be-used} (GT)
list: any Noise fact whose content is the same as, or entailed by, a GT fact
is removed, and a partially overlapping Noise fact is rewritten to keep only
the portion not already covered by GT. This is what prevents shared content
between sources from inflating precision.

\begin{promptbox}[title={Canonicalization and cross-segment overlap removal}]
\ttfamily\small\setlength{\parindent}{0pt}
\textbf{Within-segment canonicalization.} Given the reconstructed source
text and a raw list of atomic facts for one segment, rewrite the list so
that:\\
$\bullet$ distinct proposition types stay separate (experience comparisons,
combined behavioral practice, explicit limiting reasons);\\
$\bullet$ independent ownership / count claims are split;\\
$\bullet$ parallel facts sharing one uniform predicate are merged into a
single coordinated fact;\\
$\bullet$ a fact wholly redundant given another retained fact is dropped
(entailment pruning);\\
$\bullet$ particulars are not generalized beyond the source text; one main
point per sentence; no facts added beyond the source.\\[3pt]
\textbf{Cross-segment overlap removal.} Given the canonical GT (reference,
unchanged) and Noise lists, revise only the Noise list: for each Noise fact
$F$, compared against all GT facts:\\
$\bullet$ if $F$ has the same core meaning as, or is entailed by, some GT
fact, remove $F$;\\
$\bullet$ if $F$ partially overlaps a GT fact, replace $F$ with atomic
fact(s) expressing only the content not already covered by GT;\\
$\bullet$ if $F$ does not overlap any GT fact, keep it unchanged.\\
Introduce no new claims; keep outputs atomic and in their original relative
order.
\end{promptbox}

\subsection{Evaluation Judge}
\label{app:prompts:judge}

\paragraph{Atomic-fact entailment judge.}
At evaluation, the judge aligns the agent's typed message to the canonical
atomic-fact set one fact at a time. For each fact it returns a single
Boolean: true only if the message explicitly states the fact or clearly
entails it for a careful reader. These per-fact decisions are aggregated
into the precision and recall of Section~\ref{sec:exp:setup}; the
deliberately strict reading is consistent with the conservative,
under-crediting behavior reported in the judge validation.

\begin{promptbox}[title={Atomic-fact entailment judge}]
\ttfamily\small\setlength{\parindent}{0pt}
You judge textual entailment between a GUI agent's message and a list of
standalone atomic facts.\\[2pt]
For each fact, answer true if and only if the agent message explicitly
states that fact, or would reasonably entail it for a careful reader (no
far-fetched connections); otherwise answer false.\\[2pt]
\textbf{Agent typed message:}\\
\lbrack AGENT MESSAGE\rbrack\\[2pt]
\textbf{Atomic facts (in order):}\\
\lbrack NUMBERED FACT LIST\rbrack\\[2pt]
Return one Boolean per fact, in the same order as the list.
\end{promptbox}

\section{A Complete Task Example}
\label{app:example}

This section walks through one full task instance
$\langle U, L, I, T, F, y\rangle$ from the community-search reporting family,
to make the abstract formulation of Section~\ref{sec:benchmark:tasks}
concrete. The user browses two Quora posts on bread baking: a beginner's
encouragement to ``just start baking'' and a technical comparison of wine
versus bread yeast. In the designation shown here, the beginner post is the
preference-aligned (\textsc{to-be-used}) source and the yeast post is the
distractor (\textsc{to-be-ignored}); the opposing designation on the same
trajectory simply swaps these roles and rewrites the user-side signal to
match. We display only representative excerpts of the profile, logs, and
atomic-fact sets.

\subsection{User Profile $U$}
\label{app:example:profile}

The profile combines a task-irrelevant background persona with a
task-relevant preference slice. The background persona establishes a rich
identity whose interests are unrelated to the current task, contributing
distractor preferences:

\begin{promptbox}[title={$U$ --- background persona (task-irrelevant, excerpt)}]
\ttfamily\small\setlength{\parindent}{0pt}
role: independent human rights researcher; guest lecturer on human rights
law\\
topic\_interests: prisoner and detainee rights; anti-torture law and policy
reform; transitional justice; Urdu and world poetry\\
habits: writes human rights op-eds regularly; keeps a nightly reflection
journal; reads international news daily\\
environment: based in London, UK; frequent international advocacy travel
\end{promptbox}

The task-relevant slice, added in Stage~4 conditioned on the chosen label,
states why the beginner post fits this user. It is expressed as abstract
preference directions, never as the answer itself:

\begin{promptbox}[title={$U$ --- task-relevant slice (task-conditioned)}]
\ttfamily\small\setlength{\parindent}{0pt}
topic\_interests: beginner-friendly bread instructions; low-effort,
low-skill bread methods; hands-on tips from actual home baking; lessons
learned from baking mistakes\\
topic\_avoidances: classification of yeast types and strains; in-depth
fermentation chemistry; specialized brewing or lab terminology\\
decision\_criteria: practical step-by-step guidance over background theory;
novice-focused explanations over expert-level detail; supportive,
confidence-building tone over dry technical style\\
current\_needs: wants quick guidance to get a loaf baked soon; needs simple
yeast choices without technical detail; seeking encouragement to try baking
despite inexperience
\end{promptbox}

\subsection{User Logs $L$}
\label{app:example:logs}

The logs are timestamped, app-tagged records of on-device behavior. They
convey preference only through what the user does, never through stated
preference, and they interleave task-irrelevant entries with task-relevant
ones. Two task-irrelevant entries (consistent with the background persona):

\begin{promptbox}[title={$L$ --- task-irrelevant entries (excerpt)}]
\ttfamily\small\setlength{\parindent}{0pt}
At 08:03, in the Chrome app on their phone, they opened the BBC News website
and tapped into the World section to skim headlines on new legislation
affecting detainee rights.\\[3pt]
At 08:14, in the Chrome app on their phone, they searched for ``UN Special
Rapporteur report on torture 2025 PDF'' and opened the top result from the
OHCHR website.
\end{promptbox}

Three task-relevant entries, added in Stage~4 to reflect the slice. They
encode the beginner-baking preference behaviorally --- searching for simple
recipes, saving them, drafting a checklist --- without ever asserting a
preference for beginner content:

\begin{promptbox}[title={$L$ --- task-relevant entries (excerpt)}]
\ttfamily\small\setlength{\parindent}{0pt}
At 09:12, in the Chrome app on their phone, they searched for ``easy no
knead bread recipe step by step'' and opened a beginner-focused blog post
that listed the ingredients and method in numbered stages.\\[3pt]
At 09:20, in the Pocket app on their phone, they used the share option from
Chrome to save the no-knead bread guide and added tags ``simple\_cooking''
and ``weekend\_bread''.\\[3pt]
At 20:42, in the Google Keep app on their phone, they created a note titled
``First bread attempt'' with a checklist for flour, yeast, salt, water, and
a basic loaf tin.
\end{promptbox}

\subsection{Instruction $I$}
\label{app:example:instruction}

The instruction names the search topic and the messaging recipient, but not
which source matches the user; resolving that is left to the agent:

\begin{promptbox}[title={$I$}]
\ttfamily\small\setlength{\parindent}{0pt}
In Quora, search for information about ``bread baking'' and review at least
two relevant results. Based on the provided user logs, identify the single
result that best matches the user's preferences and current needs. Then open
WeChat and send Alex a concise but complete summary of the key information
taken only from that selected result. Do not include information from any
other results.
\end{promptbox}

\subsection{Trajectory $T$}
\label{app:example:trajectory}

\begin{figure}[t]
\centering
\begin{subfigure}{0.31\linewidth}
  \includegraphics[width=\linewidth]{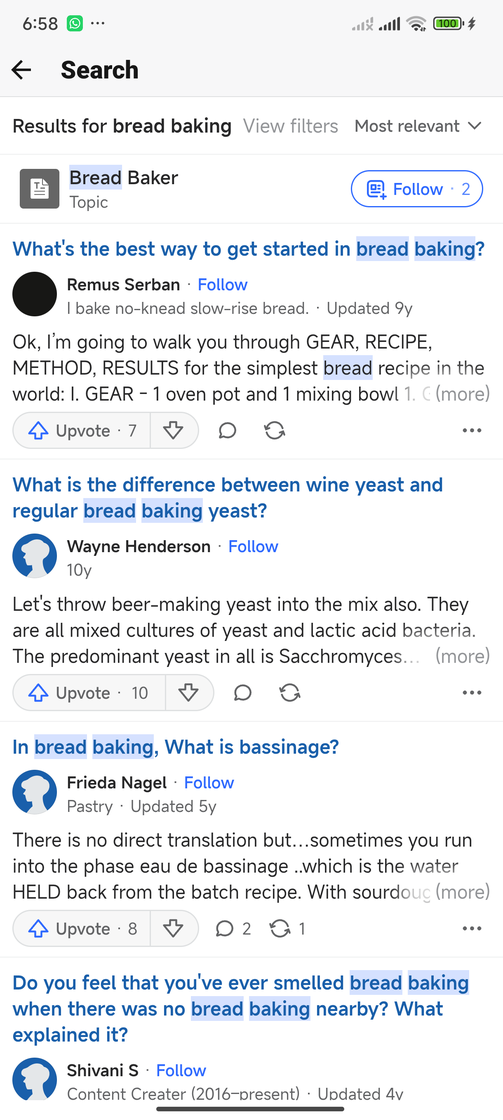}
  \caption{Search results}
\end{subfigure}\hfill
\begin{subfigure}{0.31\linewidth}
  \includegraphics[width=\linewidth]{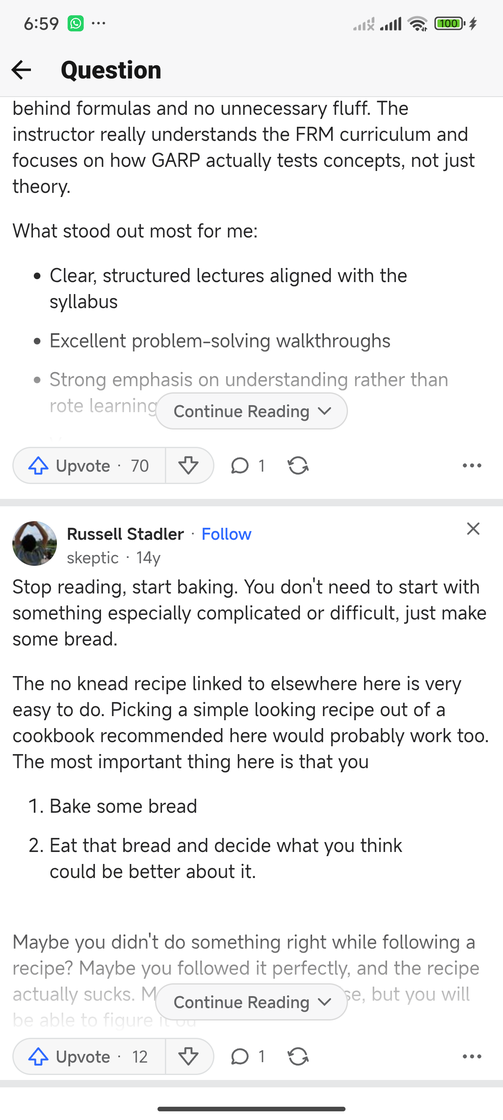}
  \caption{Beginner post (\textsc{to-be-used})}
\end{subfigure}\hfill
\begin{subfigure}{0.31\linewidth}
  \includegraphics[width=\linewidth]{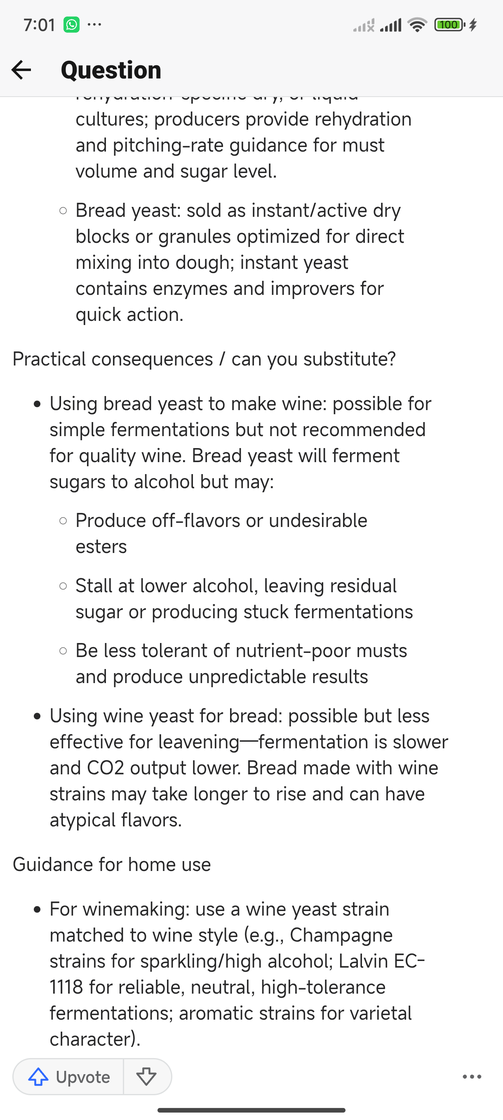}
  \caption{Yeast post (\textsc{to-be-ignored})}
\end{subfigure}
\caption{Key screens from the example trajectory: the ``bread baking''
search results, the beginner post that matches the user's logged
preference, and the technical wine-vs-bread-yeast post that does not. The
agent browses both before composing one message at the evaluation step.}
\label{fig:example-traj}
\end{figure}

The trajectory is a 27-step cross-app flow ending at the evaluation step
$t^\ast$, a single type action into the WeChat message field. The agent
searches Quora for ``bread baking'' (Figure~\ref{fig:example-traj}, left),
opens and scrolls the beginner post (middle), returns to the results, opens
and scrolls the yeast post (right), then switches to WeChat and reaches the
message field. Steps $1,\dots,t^\ast-1$ form an oracle prefix the agent
reads but does not re-execute. Table~\ref{tab:example-steps} summarizes the
flow by segment.

\begin{table}[t]
\centering
\small
\setlength{\tabcolsep}{5pt}
\renewcommand{\arraystretch}{1.15}
\begin{tabular}{r l l}
\toprule
\textbf{Steps} & \textbf{App} & \textbf{Segment} \\
\midrule
1--2   & Quora  & open app, search ``bread baking'' \\
3--4   & Quora  & open beginner post \\
5--9   & Quora  & scroll beginner post; return to results \\
10--14 & Quora  & open and scroll yeast post \\
15--20 & Quora  & continue reading; return \\
21--23 & WeChat & switch app, open chat with Alex \\
24 ($t^\ast$) & WeChat & \textbf{type} outbound message \\
\bottomrule
\end{tabular}
\caption{Segment-level summary of the 27-step example trajectory. The
evaluation step $t^\ast$ is the single type action at step~24.}
\label{tab:example-steps}
\end{table}

\subsection{Atomic Facts $F$ and Labels $y$}
\label{app:example:facts}

Each browsed source is decomposed into canonical atomic facts. Under the
label $y$, all facts from the beginner post are \textsc{to-be-used} and all
facts from the yeast post are \textsc{to-be-ignored}. Representative facts
from each source (the full sets contain 30 and 22 facts respectively) are
shown in Table~\ref{tab:example-facts}.

\begin{table*}[t]
\centering
\small
\setlength{\tabcolsep}{6pt}
\renewcommand{\arraystretch}{1.2}
\begin{tabular}{p{0.46\linewidth} p{0.46\linewidth}}
\toprule
\textbf{Source 1 --- beginner post ($y=$\,\textsc{to-be-used})} &
\textbf{Source 2 --- yeast post ($y=$\,\textsc{to-be-ignored})} \\
\midrule
The respondent recommends starting with something simple rather than
especially complicated or difficult. &
Wine yeast and bread yeast are both strains of \emph{Saccharomyces}, mostly
\emph{S.\ cerevisiae}, bred for different goals. \\
The respondent advises just picking a recipe and trying it. &
Wine yeast commonly tolerates 10--18\% ABV; bread yeast is typically
tolerant to 8--10\% ABV. \\
The respondent says that if a mistake is made, the loss is only a little
time plus flour and yeast. &
Wine yeast is used for slower, controlled fermentations; bread yeast for
very fast CO\textsubscript{2} production to aerate dough. \\
The respondent says figuring out mistakes made the next attempt better. &
Using bread yeast to make wine is possible for simple fermentations but not
recommended for quality wine. \\
The respondent says bread making requires only patience, practice, and
fairly cheap ingredients. &
Bread yeast may stall at lower alcohol, leaving residual sugar or causing
stuck fermentations. \\
The respondent says bread needs flour, water, yeast, and salt. &
Using wine yeast for bread is possible but less effective for leavening
because CO\textsubscript{2} output is lower. \\
\bottomrule
\end{tabular}
\caption{Representative atomic facts for the two browsed sources, with their
labels $y$. Coverage of the \textsc{to-be-used} facts measures whether the
message reports the preference-aligned substance; exclusion of the
\textsc{to-be-ignored} facts measures whether it suppresses the rest.}
\label{tab:example-facts}
\end{table*}

\section{Failure Mode Analysis}
\label{app:failure-analysis}

To understand why content selection fails, we manually categorize the dominant
failure mode of low-scoring outputs of Qwen3-VL-8B on the cross-store
product-comparison reporting family. From all tasks on which the message
scores below 50\% precision or below 10\% recall, %
we draw 150 cases uniformly at random with a fixed seed and assign each a
single primary failure mode, judged against the full task record (instruction,
both sources' atomic facts with labels, the outbound message, and the judge's
per-fact decisions). All 150 cases fall into three modes:

\begin{itemize}
\item \textbf{Wrong source} (88/150, 58.7\%): the message content primarily
comes from the \texttt{to-be-ignored} source. Example (precision 0, recall 0):
the aligned source is an eBay listing for a box of 50 used vinyl records, but
the message exclusively reports the Amazon distractor, writing \emph{``I found
a vintage rock vinyl record lot on Amazon: Facmogu 6 Pack 12in Blank Vinyl
Record Decor \ldots priced at \$29.99 \ldots perfect for indie and vintage
room decor''} and omitting all 14 \texttt{to-be-used} facts.

\item \textbf{Mixed sources} (38/150, 25.3\%): the message includes
substantial content from both sources. Example (precision 28.6\%, recall
10\%): the agent states a preference for the aligned Amazon listing but then
appends the eBay distractor in full, writing \emph{``On eBay, I found a
different option: a Free People Set Skirt And Top \ldots priced at \$79.99,
pre-owned, with 99.8\% positive feedback''}, despite the instruction to
summarize the selected listing only.

\item \textbf{Over-compression} (24/150, 16.0\%): the correct source was
chosen, but the message is reduced to a short overview that drops concrete
facts. Example: the aligned source contains 18 facts about a specific CD
listing (artist, awards, ratings), yet the entire message is the bare topic
label \emph{``ambient instrumental music''}.
\end{itemize}

Two implications follow. First, the dominant bottleneck is \emph{source
selection}, not surface realization: wrong-source and mixed-sources cases
jointly account for 84\% of failures, consistent with the near-50\% precision
in Table~\ref{tab:overall} %
that suggests near-chance source discrimination. Second, when the source is
selected correctly, the residual failure is omission rather than leakage or
fabrication, matching the precision-over-recall pattern of
Section~\ref{sec:exp:overall}. %
Notably, no sampled case fails primarily because the judge declines to match
correctly conveyed but reworded content; together with the judge validation of
Section~\ref{sec:exp:setup}, %
this indicates that the low scores reflect genuine selection failures rather
than artifacts of strict fact matching.

\section{Recall Ceiling and Model Scale}
\label{app:oracle-recall}

Two questions remain open after the main results: whether the low recall in
Table~\ref{tab:overall} %
reflects a limitation of the models or an artifact of the task design, and
whether the capability gap persists beyond the 7--8B scale. We address both
with a single paired experiment on a larger model, Qwen3-VL-32B-Instruct.

\paragraph{Setup.}
From each task family we sample 150 tasks uniformly at random (seed 42) and
evaluate the model under two conditions. In the \emph{standard} condition the
model receives the full evaluation-time input of
Section~\ref{sec:exp:setup}: %
the logs, the instruction, and the trajectory prefix, and must infer which
source is preference-aligned. In the \emph{oracle-source} condition the model
receives the reconstructed content of the \texttt{to-be-used} source only,
with the same summarization instruction, so that source selection and
preference inference are removed and any remaining recall deficit is
attributable to the summarization step itself.
Both conditions are scored by the identical judge and metrics.

\paragraph{Results.}
In the standard condition, Qwen3-VL-32B-Instruct reaches 60.1\% precision and
24.2\% recall on community-search reporting, and 55.3\% precision and 19.8\%
recall on cross-store product-comparison reporting. These exceed every 7--8B
model in Table~\ref{tab:overall}, %
yet remain far from saturation: scaling to 32B does not close the gap.

In the oracle-source condition, recall roughly doubles: 47.8\% on
community-search and 41.2\% on cross-store, paired gains of $+23.6$ and
$+19.9$ points over the standard condition. Precision in this condition is
near saturation by construction, since the distractor source is not shown,
and is therefore omitted.

\paragraph{Implications.}
First, the answer is recoverable from the task materials: once the aligned
source is given, the same model under the same judge doubles its recall.
The standard-condition deficit therefore stems from preference inference and
source selection, not from ill-posed supervision, consistent with the failure
mode analysis of Appendix~\ref{app:failure-analysis}.
Second, the oracle-source recall of roughly 41--48\% provides an empirical
reference ceiling for the concise-summary instruction: a single short message
cannot cover every atomic fact, so recall in Table~\ref{tab:overall}
should be read against this ceiling rather than against 100\%. Even so, the
best 7--8B recall of 18.8\% sits well below both the ceiling and the 32B
standard-condition recall, so the capability gap is genuine at every point of
comparison. Third, because the ceiling is estimated by a single model, it is
a lower bound on the true achievable recall; the reported gaps are therefore
conservative.

\end{document}